\documentclass{article} 
\usepackage{iclr2027_conference,times}

\usepackage{amsmath,amsfonts,bm}

\def\eqref#1{equation~\ref{#1}}

\def\1{\bm{1}}

\DeclareMathAlphabet{\mathsfit}{\encodingdefault}{\sfdefault}{m}{sl}
\SetMathAlphabet{\mathsfit}{bold}{\encodingdefault}{\sfdefault}{bx}{n}

\usepackage{hyperref}
\usepackage{url}
\usepackage{graphicx} 
\usepackage{caption}
\usepackage{subcaption}
\usepackage{wrapfig}
\usepackage{amsfonts}       
\usepackage{xcolor}
\usepackage{amsmath}
\usepackage{nicefrac}       
\usepackage{booktabs}       
\usepackage[table]{xcolor}

\title{FlowGMAE: Physics-Constrained Virtual Sensing for Anomaly Detection Beyond Sensor Coverage}

\author{Delaram Pirhayatifard \\
Department of Electrical and Computer Engineering \\
Rice University \\
Houston, TX, USA
}

\iclrfinalcopy 
\begin{document}

\maketitle

\begin{abstract}
Real-world flow networks are only partially observed. Sensors are typically installed on only a subset of edges, leaving much of the network without direct measurements. As a result, the network state is only partially known, and anomalous events outside sensor coverage can easily go undetected. We introduce \textbf{FlowGMAE}, a physics-constrained graph learning framework for
learning virtual sensors on partially observed networks. We make three main contributions:
(1) a physics-guided graph masked autoencoder operating on the full physical network, with incidence-aware message passing and adaptive masking;
(2) a decoder in which conservation directly parameterizes the reconstruction space, analytically determining the constrained component of missing flow while learning only the remaining degrees of freedom; and
(3) transferable virtual sensing that combines a time-series foundation model (TSFM) with graph learning for zero-shot transfer and anomaly detection beyond sensor coverage.
 Experiments on physical flow networks show that FlowGMAE substantially improves flow reconstruction
over diverse baselines, with particularly strong gains as the distance from
observed sensors increases. Moreover, anomalies on unobserved edges remain
detectable from the reconstructed flows, demonstrating the potential of virtual
sensing to extend monitoring beyond the physical sensor network.
\end{abstract}

\section{Introduction}

\begin{wrapfigure}[17]{r}{0.35\linewidth}
  \vspace{0.5\baselineskip}  
  \centering
  \includegraphics[width=0.8\linewidth]{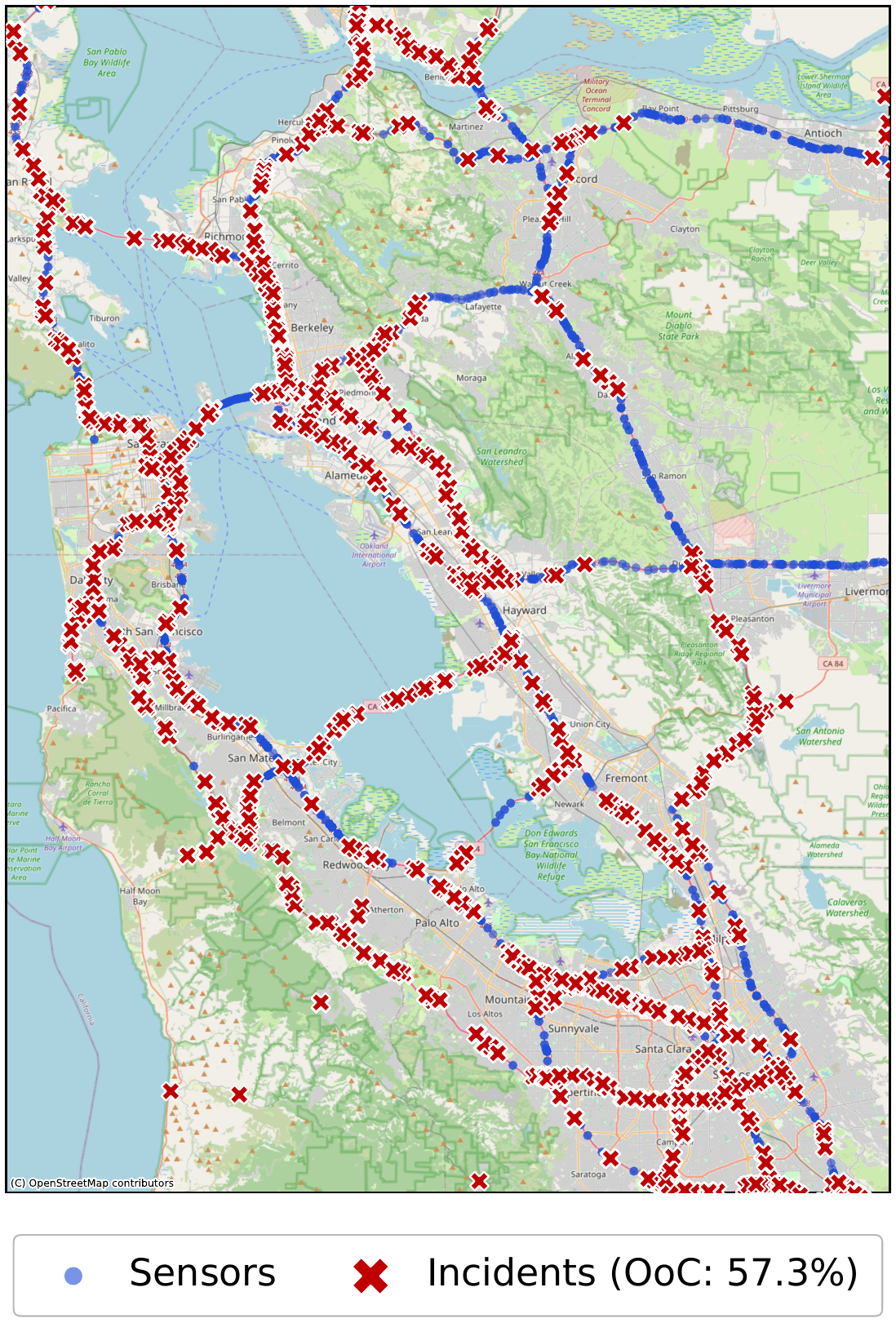}
  \caption{Significant number ($\sim$57.3\%) of incidents occur outside of sensor coverage in PeMSD4.}
  \label{fig:method_overview}
\end{wrapfigure}

Critical infrastructure such as road and power networks rely on monitoring flows to detect disruptions, such as traffic incidents or line faults. Yet high sensor deployment and maintenance costs leave large portions of these networks unmonitored \citep{kaiser2026sensor,peddiraju2024incidentnet}. This \emph{observability gap} limits both network state estimation and anomaly detection on edges without sensors \citep{peddiraju2024incidentnet, zhou2025network}. Figure~\ref{fig:method_overview} illustrates this challenge: approximately 57.3\% of incidents in PeMSD4 occur outside sensors. Our goal is therefore to reconstruct flows across the full physical network and detect anomalies beyond monitored locations. 

Existing approaches to network state estimation are broadly model-driven or data-driven. Model-driven methods use governing equations but often require detailed system parameters and struggle with real-world nonlinear dynamics \citep{huang2023limitations, koch2022physics}. Data-driven methods, particularly spatio-temporal graph neural networks (ST-GNNs), learn complex dependencies from observations \citep{yu2017spatio, li2017diffusion, mallick2020graph}, but may produce physically inconsistent estimates under sparse sensing \citep{hou2023graphmae2, zhang2023mask, zhang2024graph}. Moreover, many graph-based methods operate on sensor networks rather than the full physical topology. Physics-informed methods bridge these approaches by incorporating physical laws through regularization or constrained reconstruction \citep{da2020combining,goswami2023physics,li2025physics}. However, combining physical consistency with full-network reconstruction and transfer across different network topologies remains challenging.

We introduce \textbf{FlowGMAE}, a physics-constrained graph masked autoencoder that operates on the full physical network, including unmonitored edges. FlowGMAE uses conservation to define the feasible reconstruction space: it analytically determines the conservation-consistent component of missing flow, while a GNN learns only the remaining degree of freedom. A pretrained time-series foundation model (TSFM) provides transferrable temporal representtions, enabling reconstruction on unseen networks without retraining. The reconstructed flows act as virtual sensors, supporting anomaly detection beyond physical sensor coverage.
Our main contributions are:
\begin{itemize}
    \item \textbf{Physics-guided graph masked learning.}
    We develop a masked autoencoder over the full physical network,
    with incidence-aware message passing and adaptive masking
    that emphasizes edges difficult to reconstruct from conservation alone.

    \item \textbf{Conservation-preserving reconstruction.}
    We analytically determine the conservation-constrained component
    of missing flows and learn only the remaining degrees of freedom
    through null-space projection.

    \item \textbf{Transferable virtual sensing.}
    We integrate pretrained temporal representations with graph learning
    to enable zero-shot transfer across different network topologies
    and anomaly detection beyond physical sensor coverage.

\end{itemize}

\section{Methodology}
\label{sec:method}

\subsection{Problem Setup \& Notation}
\label{sec:problem}

We first introduce the problem setup for a partially observed flow network. We define the network and its edge-level variables, describe the flow conservation constraint and sparse sensing setting, and then formulate the flow imputation and anomaly scoring tasks.

\paragraph{Network Topology.}
We consider a flow network as a directed graph $\mathcal{G} = (\mathcal{V}, \mathcal{E})$, where $\mathcal{V}$ denotes the set of $N=|\mathcal{V}|$ nodes and $\mathcal{E}$ denotes the set of $M=|\mathcal{E}|$ edges. We assume that $\mathcal{G}$ represents the full physical network, including both instrumented and uninstrumented edges, rather than a graph defined only over sensor locations. Each edge represents a physical connection along which flow occurs, while nodes represent the locations where these connections meet. In a road network, for example, edges correspond to road segments and nodes to junctions; in a power grid, edges correspond to transmission lines and nodes to buses.
To represent flow conservation, we define the \emph{node-edge incidence matrix} $\mathbf{B} \in \{-1, 0, 1\}^{N \times M}$. For a node $v$ and edge $e$, $B_{v,e} = 1$ if $e$ enters $v$, $B_{v,e} = -1$ if $e$ leaves $v$, and $B_{v,e} = 0$ otherwise. We call a node \emph{internal} if there is no external source or sink at that node, and denote the corresponding rows of $\mathbf{B}$ by $\mathbf{B}_{\mathrm{int}}$.

\paragraph{Network Variables.}
We denote the flow on each edge $e \in \mathcal{E}$ at time step $t$ by $q_{e,t} \in \mathbb{R}$. For example, flow may represent vehicles per hour on a road segment or active power on a transmission line. In addition to flow, the network may provide other edge-level measurements, which we denote by $\mathbf{x}_{e,t} \in \mathbb{R}^{p_a}$, such as speed and occupancy in traffic networks. We further denote static edge-level features by $\mathbf{f}_e \in \mathbb{R}^{p_f}$, which may include information such as road length, number of lanes, or capacity for road networks. We use flow to impose the physical constraints of the network, while the auxiliary measurements and edge features provide complementary information for recovering flow on unobserved edges. Let $\mathbf{Q} \in \mathbb{R}^{M \times T}$ denote the flow matrix over $T$ time steps, with $\mathbf{q}_t \in \mathbb{R}^M$ denoting the flow vector at time $t$. Similarly, let $\mathcal{X} \in \mathbb{R}^{M \times T \times p_a}$ denote the auxiliary measurements and $\mathbf{F} \in \mathbb{R}^{M \times p_f}$ the static edge-level features.

\paragraph{Physical Constraint.}
A valid flow field satisfies flow conservation at internal nodes:
\begin{equation}
    \mathbf{B}_{\mathrm{int}}\mathbf{q}_t = \mathbf{0}.
    \label{eq:conservation}
\end{equation}
The equation above indicates the total flow entering an internal node equals the total flow leaving it. For example, this corresponds to vehicle conservation at a road junction or power balance at a bus with no generation or load. 


\paragraph{Sparse Observability.}
In this work, we assume that flow and auxiliary measurements are available only on a subset of edges $\mathcal{E}_{\mathrm{obs}} \subset \mathcal{E}$, while static edge features are available independently of the sensing pattern. We define a binary mask $\mathbf{m} \in \{0,1\}^M$, where $m_e = 1$ for a monitored edge and $m_e = 0$ for an unmonitored edge, and let $\mathcal{E}_{\mathrm{mis}} = \mathcal{E} \setminus \mathcal{E}_{\mathrm{obs}}$ and $d=|\mathcal E_{\mathrm{mis}}|$. The observed flow and auxiliary measurements are given by
\[
\mathbf{Q}^{\mathrm{obs}} = \mathbf{Q} \odot \mathbf{m},
\qquad
\mathcal{X}^{\mathrm{obs}} = \mathcal{X} \odot \mathbf{m},
\]
where $\mathbf{m}$ is broadcast over time and, for $\mathcal{X}^{\mathrm{obs}}$, over the auxiliary measurement channels. At time step $t$, we denote the corresponding zero-filled slices by $\mathbf{q}_t^{\mathrm{obs}} \in \mathbb{R}^M$ and $\mathbf{X}_t^{\mathrm{obs}} \in \mathbb{R}^{M \times p_a}$ (with rows $\mathbf{x}_{e,t}^{\mathrm{obs}} \in \mathbb{R}^{p_a}$).

\paragraph{Task Formulation.}
We consider anomaly detection under sparse observability as two related sub-tasks:
\begin{enumerate}
    \item \textbf{Conservation-Guided Flow Imputation:}
    Given the observed flow and auxiliary measurements, together with the network structure and static edge features, we learn a mapping
    \[
    f_{\theta}\!\left(
        \mathbf{Q}^{\mathrm{obs}},
        \mathcal{X}^{\mathrm{obs}},
        \mathbf{F},
        \mathcal{G},
        \mathbf{B}
    \right)
    \rightarrow
    \hat{\mathbf{Q}},
    \]
    where $\hat{\mathbf{Q}} = [\hat{\mathbf{q}}_1, \dots, \hat{\mathbf{q}}_T] \in \mathbb{R}^{M \times T}$ denotes the reconstructed flow over the full network subject to the conservation constraint in Eq.~\ref{eq:conservation} at each time step $t$.

    \item \textbf{Anomaly Scoring:}
    Given the reconstructed flow, we compute an edge-level anomaly score
    \[
    \hat{s}_{e,t}=g\!\left(\hat{q}_{e,t}\right),
    \]
    where larger values indicate a stronger deviation from the expected flow behavior at edge $e$ and time $t$.
\end{enumerate}

Observed flows and the conservation constraints are generally not sufficient to uniquely recover the flows on edges with missing measurements, $\mathcal{E}_{\mathrm{mis}}$. Instead, they restrict the missing flows to a set of feasible solutions that are consistent with the observed network state. In this section, we describe how we use this structure to separate the reconstruction problem into two parts: the component that can be obtained directly from conservation, and the remaining ambiguity, which we seek to resolve from data through a GNN-based architecture that operates within the conservation-defined feasible space. We provide a table of notations in Appendix~\ref{app:notation}.


\subsection{Physics-Constrained Flow Space}
\label{sec:feasible}

Let $\mathbf{x}_t \in \mathbb{R}^{d}$ collect the unknown flows on the unobserved edges, and let $\mathbf{H} \in \{0,1\}^{M\times d}$ denote the insertion matrix that maps these flows to their corresponding edges in the full network. The complete flow vector can then be written as
\begin{equation}
    \mathbf{q}_t
    =
    \mathbf{q}_t^{\mathrm{obs}}
    +
    \mathbf{H}\mathbf{x}_t,
    \label{eq:full_flow}
\end{equation}
where $\mathbf{q}_t^{\mathrm{obs}}$ contains the observed flows on monitored edges and zeros on unobserved edges. Substituting Eq.~\ref{eq:full_flow} into the conservation constraint gives the following linear system for the missing flows:
\begin{equation}
    \mathbf{A}\mathbf{x}_t
    =
    \mathbf{c}_t,
    \qquad
    \mathbf{A} = \mathbf{B}_{\mathrm{int}}\mathbf{H},
    \qquad
    \mathbf{c}_t = -\mathbf{B}_{\mathrm{int}}\mathbf{q}_t^{\mathrm{obs}}.
    \label{eq:linear_system}
\end{equation}
Under the conservation assumption, the missing flows satisfy this system.
In practice, measurement noise may make the observed system only
approximately consistent. We therefore use the minimum-norm least-squares
solution $\mathbf{x}_t^p = \mathbf{A}^\dagger\mathbf{c}_t$, where $\mathbf{A}^\dagger$
denotes the Moore--Penrose pseudoinverse~\citep{penrose1955generalized}. This particular solution, however, does not fully characterize the missing flows. Let
$\mathbf{P} = \mathbf{I}_d-\mathbf{A}^\dagger\mathbf{A}$ denote the orthogonal
projection onto the null space of $\mathbf{A}$ \citep{lu2021physics}.
Since $\mathbf{A}\mathbf{P}=\mathbf{0}$, the set of minimum-residual solutions can be expressed as
\begin{equation}
    \mathbf{x}_t
    =
    \mathbf{x}_t^p+\mathbf{r}_t,
    \qquad
    \mathbf{r}_t \in \operatorname{null}(\mathbf{A}).
    \label{eq:decomposition}
\end{equation}
This decomposition separates the part of the missing flow obtained directly from the observations and conservation constraints, $\mathbf{x}_t^p$, from the remaining unresolved variation $\mathbf{r}_t$. The dimension of this unresolved space is
$d-\operatorname{rank}(\mathbf{A})$, and thus depends on both sensor coverage and sensor placement in the network.

\subsection{Graph Learning in the Feasible Flow Space}
\label{sec:model}

\paragraph{Physics-Guided Learnable Masking.}

Conservation constrains some missing flows more strongly than others. We group candidate sensor edges according to how much freedom remains after applying conservation, from strongly constrained to highly underdetermined, and partition them into $K$ equal-sized groups.
Rather than masking all groups uniformly, we learn a sampling probability $p_{\boldsymbol{\alpha},k}$ for each group, parameterized by learnable logits $\alpha_k$ through a softmax:
\begin{equation}
    p_{\boldsymbol{\alpha},k} =
    \frac{\exp(\alpha_k)}
    {\sum_{j=1}^{K}\exp(\alpha_j)}.
\end{equation}
The masking policy emphasizes groups with larger reconstruction errors, while the reconstruction model learns to recover their missing flows:
\begin{equation}
    \min_{\theta}\max_{\boldsymbol{\alpha}}\;
    \mathbb{E}_{\tilde{\mathbf{m}}\sim p_{\boldsymbol{\alpha}}}
    \left[
        \mathcal{L}_{\mathrm{rec}}
        (\theta;\tilde{\mathbf{m}})
    \right],
    \label{eq:learnable_masking}
\end{equation}
where $\tilde{\mathbf{m}}$ denotes the sampled training mask and $p_{\boldsymbol{\alpha}}$ is the learned sampling distribution over the $K$ groups. This encourages FlowGMAE to learn from physically challenging masking patterns while reconstructing flows within the conservation-constrained space. \textcolor{black}{Further details on the masking procedure, data splits, and comparison with uniform masking are provided in Appendix~\ref{app: masking}.}

\paragraph{Physics-Aware Message Passing (Encoder).}
We initialize the representation of each edge using the available edge information,
the conservation-derived particular solution, and a pretrained temporal
representation. Since unobserved edges do not have measured flow histories, we
construct a proxy flow at each time step $\tau$ using the measurement when
available and the particular solution otherwise:
\begin{equation}
    q_{e,\tau}^{\mathrm{proxy}}
    =
    \begin{cases}
        q_{e,\tau}^{\mathrm{obs}}, & m_e=1,\\
        (\mathbf H\mathbf x_\tau^p)_e, & m_e=0.
    \end{cases}
    \label{eq:proxy_flow}
\end{equation}
We then encode the causal history of each edge using a frozen time-series
foundation model (TSFM):
\begin{equation}
    \mathbf z_{e,t}^{\mathrm{temp}}
    =
    \psi\!\left(
        f_{\mathrm{TSFM}}
        \left(q_{e,t-W:t-1}^{\mathrm{proxy}}\right)
    \right),
    \label{eq:temporal_embedding}
\end{equation}
where $W$ denotes the history length, $f_{\mathrm{TSFM}}$ is a frozen pretrained
time-series foundation model, and $\psi$ is a trainable projection layer.
Measurements from masked or unmonitored edges are never provided to the
TSFM. We learn the unresolved component from data by conditioning on
\begin{equation}
    \mathcal C_t
    =
    \left(
        \mathcal G,
        \mathbf q_t^{\mathrm{obs}},
        \mathbf{X}_t^{\mathrm{obs}},
        \mathbf F,
        \mathbf m,
        \mathbf x_t^p
    \right).
\end{equation}
We next use a graph-based encoder to capture how the remaining feasible flow variation depends on the observed network state.

The initial edge representation is then
\begin{equation}
    \mathbf h_{e,t}^{(0)}
    =
    \mathbf W_{\mathrm{in}}
    \left[
        q_{e,t}^{\mathrm{obs}},\;
        \mathbf x_{e,t}^{\mathrm{obs}},\;
        \mathbf f_e,\;
        m_e,\;
        (\mathbf H\mathbf x_t^p)_e,\;
        \mathbf z_{e,t}^{\mathrm{temp}}
    \right].
    \label{eq:edge_initialization}
\end{equation}
where the flow and auxiliary measurements are set to zero on unobserved edges. Inspired by graph-based physical
solvers~\citep{brandstetter2022message}, we use the incidence structure to exchange information through shared
junctions. At each layer $\ell$, we first aggregate the signed edge
representations at each node, then form an edge message from the
representations of its two endpoints, and finally update the edge
representation:
\begin{subequations}
\label{eq:physics_message_passing}
\begin{align}
    \mathbf{n}_t^{(\ell)}
    &=
    \mathbf{B}\,\mathbf{h}_t^{(\ell)},
    \label{eq:physics_message_passing_a}
    \\[2mm]
    \mathbf{g}_{e,t}^{(\ell)}
    &=
    \sigma\!\left(
        \mathbf{W}^{(\ell)}\mathbf{n}_{v,t}^{(\ell)}
    \right)
    +
    \sigma\!\left(
        \mathbf{W}^{(\ell)}(-\mathbf{n}_{u,t}^{(\ell)})
    \right),
    \label{eq:physics_message_passing_b}
    \\[2mm]
    \mathbf{h}_{e,t}^{(\ell+1)}
    &=
    \operatorname{LayerNorm}\!\left(
        \mathbf{h}_{e,t}^{(\ell)}
        +
        \operatorname{MLP}\!\left(
            [\mathbf{h}_{e,t}^{(\ell)} \,\|\, \mathbf{g}_{e,t}^{(\ell)}]
        \right)
    \right),
    \label{eq:physics_message_passing_c}
\end{align}
\end{subequations}
where $u$ and $v$ denote the source and destination nodes of edge $e$,
respectively. Specifically, Eq.~\ref{eq:physics_message_passing_a}
aggregates the signed edge representations at each node,
Eq.~\ref{eq:physics_message_passing_b} combines the information from the two
endpoints of each edge, and Eq.~\ref{eq:physics_message_passing_c} updates
the edge representation through a residual MLP block.
After $L$ layers, the encoder generates
\begin{equation}
    \mathbf h_t
    =
    f_{\mathrm{enc}}(\mathcal C_t),
    \label{eq:encoder}
\end{equation}
which summarizes the observed network state, its temporal context, and the
information propagated through the network topology. This representation
provides the data-driven signal used to resolve the remaining degrees of
freedom that are not determined by the conservation constraints alone.

\paragraph{Feasible Flow Completion (Decoder).}
Given the learned edge representations $\mathbf h_t$, we first predict an unconstrained residual for the unobserved edges:
\begin{equation}
    \widetilde{\mathbf r}_t
    =
    \mathbf H^\top
    f_{\mathrm{dec}}(\mathbf h_t)
    \in \mathbb R^d,
    \label{eq:raw_residual}
\end{equation}
where $f_{\mathrm{dec}}$ is a decoder head that produces residual flow predictions, and $\mathbf H^\top$ restricts these predictions to the unobserved edges. We then project the predicted residual and combine it with the particular solution:
\begin{equation}
    \widehat{\mathbf x}_t
    =
    \mathbf x_t^p
    +
    \mathbf P \widetilde{\mathbf r}_t.
    \label{eq:flow_completion}
\end{equation}
The complete flow field is then obtained by inserting the recovered missing flows into the observed network state as in Eq.~\ref{eq:full_flow}. The projection enforces that the learned correction does not alter the conservation residual of the solution, while allowing the decoder to resolve the remaining ambiguity from the observed network state.

\paragraph{Training Objective.}
  During training, the instrumented edges are split into three disjoint sets,
  $\mathcal{E}_{\mathrm{obs}} = \mathcal{E}_{\mathrm{input}} \cup \mathcal{E}_{\mathrm{sup}} \cup \mathcal{E}_{\mathrm{eval}}$,
  where $\mathcal{E}_{\mathrm{eval}}$ is held out for evaluation, and at each training step the learnable masking policy $\tilde{\mathbf{m}} \sim p_{\boldsymbol{\alpha}}$ partitions the remaining candidate edges $\mathcal{E}_{\mathrm{obs}} \setminus \mathcal{E}_{\mathrm{eval}}$ into observed inputs $\mathcal{E}_{\mathrm{input}}$ ($\tilde{m}_e = 1$) and masked supervision targets $\mathcal{E}_{\mathrm{sup}}$ ($\tilde{m}_e = 0$).
  For every edge in $\mathcal{E}_{\mathrm{sup}} \cup \mathcal{E}_{\mathrm{eval}}$, its flow and auxiliary measurements
  are removed from $\mathbf{q}^{\mathrm{obs}}_t$ and
  $\mathbf{X}^{\mathrm{obs}}_t$, respectively, for all time steps.
  The corresponding observation mask $\tilde{\mathbf{m}}$ and conservation-defined feasible
  space are therefore constructed using only the edges in
  $\mathcal{E}_{\mathrm{input}}$. The recorded flows on $\mathcal{E}_{\mathrm{sup}}$ are retained
  only as reconstruction targets, and those on $\mathcal{E}_{\mathrm{eval}}$ are never used during training.
  Let $\Omega$ denote the pairs $(e,t)$ with $e \in \mathcal{E}_{\mathrm{sup}}$, $t$ in the training period, and a recorded flow. We optimize
  \begin{equation} \label{eq:loss}
      \mathcal{L}_{\mathrm{rec}}
      =
      \frac{1}{|\Omega|}
      \sum_{(e,t) \in \Omega}
      \left(\hat{q}_{e,t} - q_{e,t}\right)^2 .
  \end{equation}
  This masking procedure trains the model to recover completely unobserved
  edges from measurements on the remaining observed edges, network structure,
  and conservation constraints. Edges that are never instrumented, and the held-out edges in $\mathcal{E}_{\mathrm{eval}}$, do not
  contribute reconstruction targets, but are inferred through the
  same conservation-constrained completion mechanism. At inference, the observation mask $\mathbf{m}$ reflects actual sensor
  availability rather than the training mask $\tilde{\mathbf{m}}$. We reconstruct
  flows on all unobserved edges using Eq.~\ref{eq:flow_completion} and combine
  them with available measurements to obtain the completed
  flow field.

\subsection{Anomaly Detection}
\label{sec:anomaly}

Our primary objective is to reconstruct the flow field beyond the available sensor coverage. We use the resulting completed flow field for downstream anomaly detection, with the goal of identifying abnormal behavior on both observed and unobserved edges. In traffic networks, for example, an incident on an uninstrumented road segment may alter the surrounding traffic state and thereby induce an abnormal reconstructed flow on that segment.

We treat anomaly detection separately from the reconstruction model. The reconstruction network is trained only to recover missing flows, while anomaly scores are computed from the completed flow field in an unsupervised manner. This separation allows the proposed reconstruction method to be paired with different downstream anomaly detectors.

\paragraph{Flow Anomaly Score.}
Normal flow behavior can vary systematically across recurring regimes. Following deviation-based time-series anomaly detection
\citep{hundman2018detecting,blazquez2021review}, we compare each reconstructed flow against its
context-dependent reference distribution. We therefore partition the training data into a set of context bins and compare each test-time flow against the reference distribution associated with its corresponding bin. Let $b_t$ denote the context bin assigned to time $t$, and let $\bar q_e(b)$ and $\sigma_e(b)$ denote the mean and standard deviation of the completed flow on edge $e$ over normal training samples assigned to bin $b$. The choice of binning function can reflect the sampling frequency and dominant periodicities of the application. For example, in road or power networks, bins may encode combinations of time of day and day of week, with finer or coarser temporal resolution depending on the data frequency. For unobserved edges, these reference statistics are estimated from their reconstructed flows during normal training periods.
Given the completed flow $\hat q_{e,t}$ at test time, we define the anomaly score as
\begin{equation}
    \hat s_{e,t}
    =
    \frac{
        \left|
            \hat q_{e,t}
            -
            \bar q_e(b_t)
        \right|
    }{
        \sigma_e(b_t)+\epsilon
    },
    \label{eq:anomaly_score}
\end{equation}
where $\epsilon > 0$ is a small constant for numerical stability, and higher scores indicate greater deviations from expected behavior.

\section{Experiments}
\label{sec:experiments}

\paragraph{Traffic.}
We build directed road graphs of \textbf{PeMS D4} (San Francisco Bay Area)
and \textbf{PeMS D7} (Los Angeles) from OpenStreetMap~\citep{openstreetmap},
retaining motorway and motorway-link segments. Unlike most traffic
benchmarks, which operate on graphs of sensor locations, we model the
full physical network, including segments without sensors. We impose
flow conservation at internal junctions, excluding sources and sinks.
Matching loop detectors to corresponding road segments yields $1{,}863$
instrumented edges in D4 ($19.9\%$) and $1{,}834$ in D7 ($20.3\%$),
with 5-minute flow measurements.
  
  \paragraph{Power.}
  \textbf{ACTIVSg2000} is a 2{,}000-bus transmission grid on the footprint of
  Texas~\citep{birchfield2017grid} with hourly load, wind and solar profiles for
  2016~\citep{li2021creation}. Edges are the $3{,}206$ lines and transformers plus one
  injection edge per bus with load or generation, connected to a common ground node, so
  that active power is conserved at every bus. Line
  flows follow from a DC power flow. A random $20\%$ of edges carry a meter that
  records active power with Gaussian noise, hourly over 2016, matching the traffic coverage. Dataset
  statistics are summarized in Table~\ref{tab:data_stats} in Appendix~\ref{app:data}.

\paragraph{Metrics.}
We report normalized MAE and $R^2$ on the held-out validation detectors and mean and standard deviation over 5 folds.

  

\paragraph{Baselines.}

We compare against \textsc{Edge Mean} (road-type mean flow),
\textsc{Neighbour Interpolation} (average of nearby sensors),
an \textsc{MLP} (feature-based prediction without message passing),
\textsc{GNN + Physics} (our encoder with a soft conservation penalty
instead of projection),
\textsc{GraphMAE2}~\citep{hou2023graphmae2}
(masked graph feature reconstruction),
\textsc{IGNNK}~\citep{wu2021inductive}
(inductive graph-based spatiotemporal kriging),
and \textsc{KITS}~\citep{xu2025kits}
(knowledge transfer for spatiotemporal imputation).
All methods use the same folds, and their hyperparameters are
selected on a validation subset of $\mathcal{E}_{\mathrm{sup}}$.
Implementation details are given in
Appendix~\ref{app:implementation}.

\subsection{Imputation performance}
\label{sec:exp_imputation}

\begin{figure}[t]
    \centering
    \includegraphics[width=\linewidth]{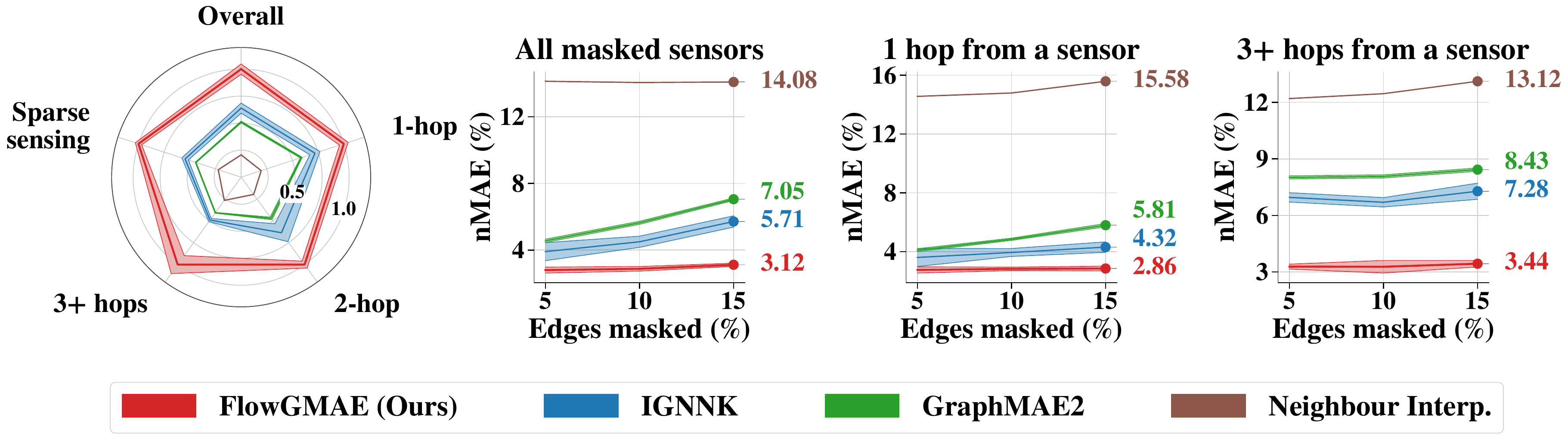}
    \caption{Robustness to sensor coverage and distance from an observed sensor (monitored segment), averaged over PeMSD4 and PeMSD7.
    \textbf{Left:} relative accuracy $\min_m \mathrm{nMAE}_m / \mathrm{nMAE}$ (1 = best model on that axis), with 10\% of edges masked, or 15\% for the \emph{Sparse sensing} axis.
    \textbf{Right:} nMAE (\%) as the share of masked edges grows, for all masked sensors, masked sensors 1 hop from a working sensor, and masked sensors 3+ hops away.
    Lines show the mean over five seeds.}
    \label{fig:robustness}
\end{figure}

Table~\ref{tab:imputation} reports flow imputation on held-out sensors
  ($E_{\text{eval}}$), averaged over the five folds. FlowGMAE achieves the best
  performance on PeMS D4 and on the power network, with nMAE of $4.33\%$ and
  $1.94\%$ against $7.53\%$ and $3.61\%$ for the strongest baseline,
  IGNNK. The gain over the graph masked autoencoder is of the same size
  ($8.64\%$ for GraphMAE2 on D4), and the corresponding $R^2$ of $0.839$ and 
  $0.690$ indicates that the reconstructed flows follow the observed variation
  closely. The method outperforms a GNN with physics as a loss regularization (GNN+physics) because a penalty does not guarantee satisfaction of the constraint, whereas the projection decoder cannot leave the conservation-consistent set. We provide an ablation on physics contribution in Table~\ref{tab:physics_ablation}.

\begin{figure}[t]
    \centering
    \begin{minipage}[t]{0.48\linewidth}
        \centering
        \includegraphics[width=0.6\linewidth]{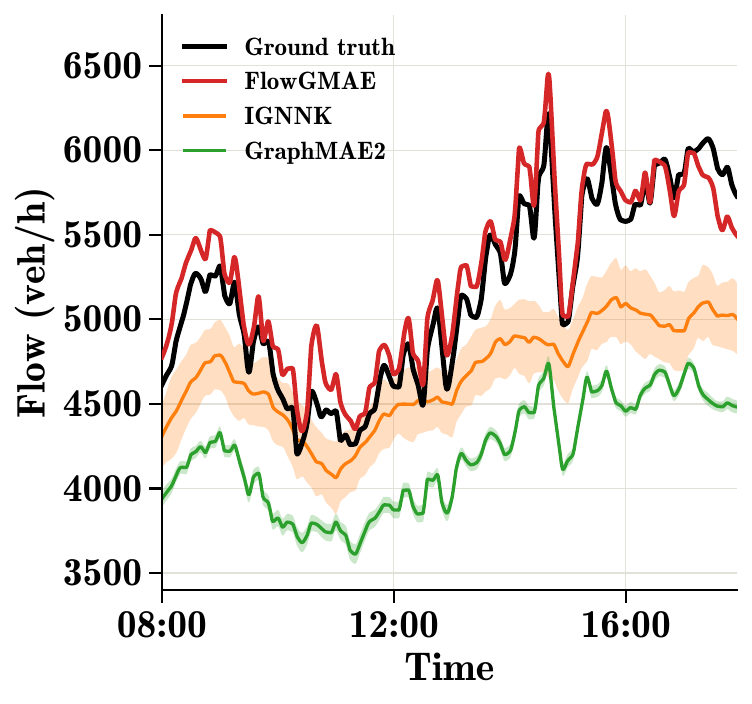}
        \caption{Flow imputation performance on a held-out masked sensor for FlowGMAE vs. baselines.}
        \label{fig:flow}
    \end{minipage}
    \hfill
    \begin{minipage}[t]{0.5\linewidth}
        \centering
        \includegraphics[width=\linewidth]{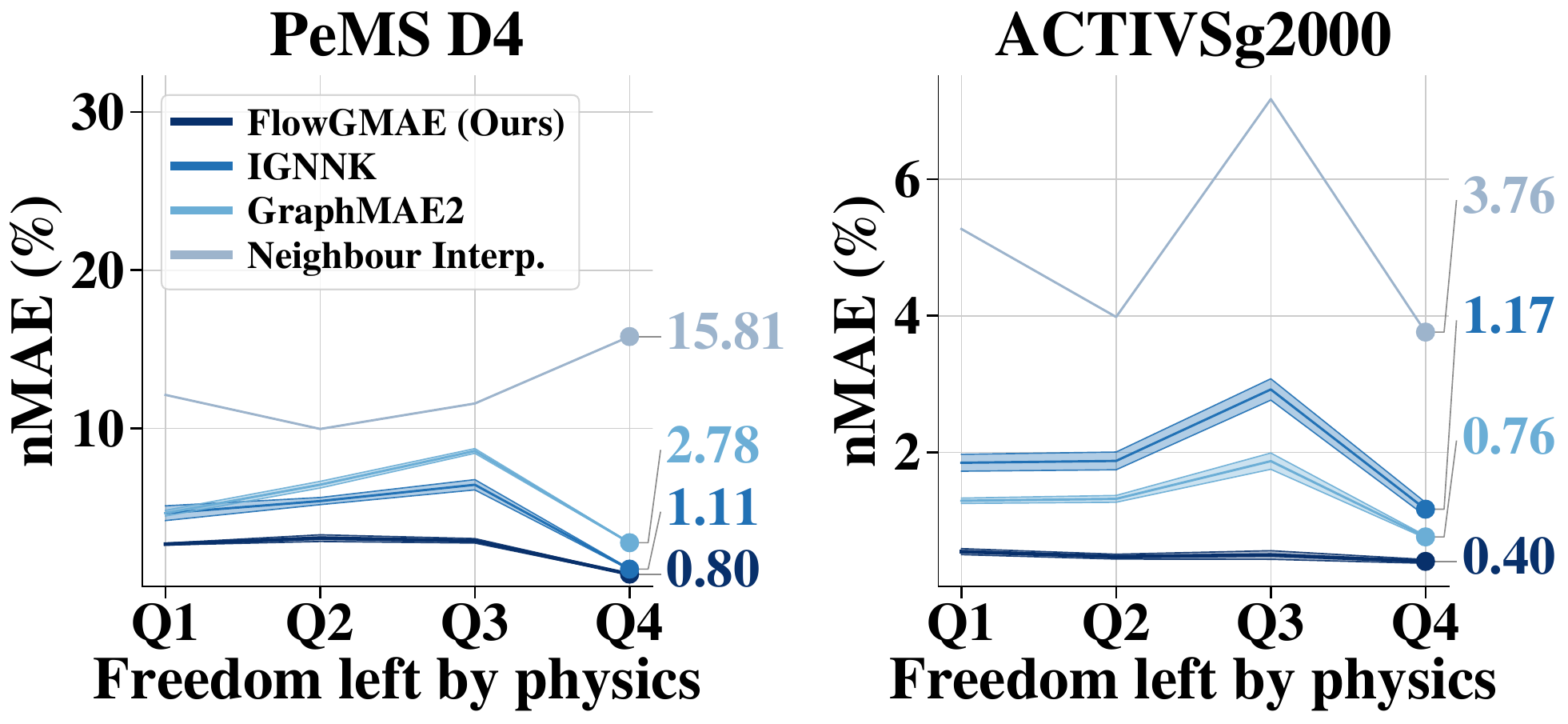}
        \caption{Imputation performance of masked sensors grouped by how much freedom conservation leaves for their flow (Q1: almost determined; Q4: unconstrained).}
        \label{fig:physics}
    \end{minipage}
\end{figure}

Figure~\ref{fig:flow} provides a representative example on a
held-out virtual sensor. FlowGMAE closely follows the true flow, including changes in both the magnitude and temporal shape of the
signal, whereas the competing methods show larger deviations.
Figure~\ref{fig:robustness} further examines performance as the sensing problem
becomes more difficult. FlowGMAE remains the strongest method as the fraction
of masked edges increases and consistently performs best across different
distances from the nearest working sensor. The advantage is particularly clear
for edges several hops away from an observed sensor, where methods that rely
primarily on nearby measurements degrade more substantially. These results
suggest that combining the physical network structure with conservation-guided
graph learning allows information to propagate beyond the immediate sensor
neighborhood, making virtual sensing effective even under sparse and spatially
distant observations.
%
%
\paragraph{Where the physics gain comes from.} 
Figure~\ref{fig:physics} shows that FlowGMAE is the most stable across Q1-Q4. Also, it gains most
over data-driven baselines when conservation partially
constrains missing flows. In these cases, physics reduces
the solution space while graph learning resolves the
remaining uncertainty. The smaller gains at either
extreme suggest that combining physics and learning is
particularly useful when neither alone is sufficient.


\begin{table}[t]
    \centering\small
    \caption{\textbf{Flow imputation on masked detectors.} nMAE is mean
    absolute error as a percentage. Learned methods report mean\,$\pm$\,standard
    deviation over five training folds. Best in bold.}
    \label{tab:imputation}
    \resizebox{\linewidth}{!}{%
    \begin{tabular}{lrrrrrr}
    \toprule
    & \multicolumn{2}{c}{PeMS D4} & \multicolumn{2}{c}{PeMS D7} & \multicolumn{2}{c}{ACTIVSg2000} \\
    \cmidrule(lr){2-3}\cmidrule(lr){4-5}\cmidrule(lr){6-7}
    Method & nMAE (\%) & $R^2$ & nMAE (\%) & $R^2$ & nMAE (\%) & $R^2$ \\
    \midrule
    Neighbour Interpolation & 12.46{\scriptsize$\,\pm\,$0.46} & 0.212{\scriptsize$\,\pm\,$0.025} & 15.78{\scriptsize$\,\pm\,$0.61} & -0.082{\scriptsize$\,\pm\,$0.067} & 5.05{\scriptsize$\,\pm\,$0.25} & -0.415{\scriptsize$\,\pm\,$0.186} \\
    Edge Mean & 10.91{\scriptsize$\,\pm\,$0.35} & 0.362{\scriptsize$\,\pm\,$0.005} & 9.82{\scriptsize$\,\pm\,$0.28} & 0.480{\scriptsize$\,\pm\,$0.015} & 3.97{\scriptsize$\,\pm\,$0.13} & 0.091{\scriptsize$\,\pm\,$0.042} \\
    MLP & 10.87{\scriptsize$\,\pm\,$0.35} & 0.363{\scriptsize$\,\pm\,$0.005} & 9.80{\scriptsize$\,\pm\,$0.27} & 0.476{\scriptsize$\,\pm\,$0.017} & 3.84{\scriptsize$\,\pm\,$0.18} & 0.098{\scriptsize$\,\pm\,$0.027} \\
    GraphMAE2~\citep{hou2023graphmae2} & 8.64{\scriptsize$\,\pm\,$0.23} & 0.577{\scriptsize$\,\pm\,$0.009} & 8.40{\scriptsize$\,\pm\,$0.43} & 0.591{\scriptsize$\,\pm\,$0.038} & 3.93{\scriptsize$\,\pm\,$0.18} & 0.076{\scriptsize$\,\pm\,$0.018} \\
    IGNNK~\citep{wu2021inductive} & 7.53{\scriptsize$\,\pm\,$0.35} & 0.605{\scriptsize$\,\pm\,$0.108} & 7.30{\scriptsize$\,\pm\,$0.11} & 0.629{\scriptsize$\,\pm\,$0.048} & 3.61{\scriptsize$\,\pm\,$0.19} & 0.168{\scriptsize$\,\pm\,$0.046} \\
    KITS~\citep{xu2025kits} & 7.63{\scriptsize$\,\pm\,$0.35} & 0.600{\scriptsize$\,\pm\,$0.036} & 7.30{\scriptsize$\,\pm\,$0.18} & 0.629{\scriptsize$\,\pm\,$0.022} & 4.34{\scriptsize$\,\pm\,$0.20} & -0.091{\scriptsize$\,\pm\,$0.080} \\
    GNN + physics & 7.55{\scriptsize$\,\pm\,$0.30} & 0.595{\scriptsize$\,\pm\,$0.063} & 7.54{\scriptsize$\,\pm\,$0.51} & 0.598{\scriptsize$\,\pm\,$0.039} & 4.88{\scriptsize$\,\pm\,$0.74} & -0.334{\scriptsize$\,\pm\,$0.336} \\
    \rowcolor{gray!15}
    \textbf{FlowGMAE} & \textbf{4.33}{\scriptsize$\,\pm\,$0.34} & \textbf{0.839}{\scriptsize$\,\pm\,$0.053} & \textbf{6.06}{\scriptsize$\,\pm\,$0.51} & \textbf{0.659}{\scriptsize$\,\pm\,$0.066} & \textbf{1.94}{\scriptsize$\,\pm\,$0.13} & \textbf{0.690}{\scriptsize$\,\pm\,$0.062} \\
    \bottomrule
    \end{tabular}}
    \end{table}
\subsection{Anomaly Detection}
\label{sec:exp_anomaly}

 A key application of virtual sensing is detecting anomalies beyond physical
  sensor coverage. We therefore evaluate whether the imputed flows are accurate
  enough to support anomaly detection on unmonitored edges. 
  We test whether reconstructed flow reveals real disruptions, using California
Highway Patrol incidents from ~\cite{caltranspems} in the test period on the held-out detectors
($E_{\text{eval}}$) for PeMSD4 and PeMSD7. Each incident is scored by the largest deviation of
Eq.~\ref{eq:anomaly_score} over $[t-2,t+6]$ and paired with a window on the
same edge and time of day on a nearby day.

\textcolor{black}{For power-grid anomalies, we simulate transmission-line outages on held-out edges \(\mathcal{E}_{\mathrm{eval}}\). Outage-induced flows are computed using DC Line Outage Distribution Factors (LODFs), equivalent to re-solving DC power flow for non-islanding outages with fixed injections. Crucially, outages alter observed sensor measurements, not just hidden targets. Each lasts 4 hours, with a median tripped flow of 39 MW. Across five folds, we evaluate 589 outages at 0.28\% prevalence, using reconstruction-based anomaly scores without access to hidden ground truth (See Appendix~\ref{app:implementation}).}

Results are averaged over the five folds.
  As shown in
  Table~\ref{tab:anomaly}, FlowGMAE achieves the best AUROC and AUPRC on all domains. The results demonstrate the potential of reconstructed flows to serve as virtual sensors, enabling anomaly detection beyond physical sensor coverage.

\begin{table}[t]
\centering\small
\caption{\textbf{Anomaly detection from each imputer's reconstruction.} Reconstructions from every imputer in Table~\ref{tab:imputation} are scored with the same detector (Eq.~\ref{eq:anomaly_score}) on the same targets.}
\label{tab:anomaly}
\resizebox{\linewidth}{!}{%
\begin{tabular}{lrrrrrr}
\toprule
& \multicolumn{2}{c}{PeMS D4 (real)} & \multicolumn{2}{c}{PeMS D7 (real)} & \multicolumn{2}{c}{ACTIVSg2000 (injected)} \\
\cmidrule(lr){2-3}\cmidrule(lr){4-5}\cmidrule(lr){6-7}
Method & AUROC & AUPRC & AUROC & AUPRC & AUROC & AUPRC \\
\midrule
  MLP & 0.500{\scriptsize$\,\pm\,$0.000} & 0.500{\scriptsize$\,\pm\,$0.000} & 0.500{\scriptsize$\,\pm\,$0.000} & 0.500{\scriptsize$\,\pm\,$0.000} & 0.499{\scriptsize$\,\pm\,$0.007} & 0.003{\scriptsize$\,\pm\,$0.000} \\
  GraphMAE2~\citep{hou2023graphmae2} & 0.752{\scriptsize$\,\pm\,$0.050} & 0.838{\scriptsize$\,\pm\,$0.037} & 0.562{\scriptsize$\,\pm\,$0.021} & 0.664{\scriptsize$\,\pm\,$0.029} & 0.500{\scriptsize$\,\pm\,$0.014} &
  0.004{\scriptsize$\,\pm\,$0.000} \\
  IGNNK~\citep{wu2021inductive} & 0.701{\scriptsize$\,\pm\,$0.048} & 0.654{\scriptsize$\,\pm\,$0.050} & 0.625{\scriptsize$\,\pm\,$0.034} & 0.588{\scriptsize$\,\pm\,$0.030} & 0.555{\scriptsize$\,\pm\,$0.011} &
  0.003{\scriptsize$\,\pm\,$0.000} \\
  KITS~\citep{xu2025kits} & 0.738{\scriptsize$\,\pm\,$0.054} & 0.777{\scriptsize$\,\pm\,$0.046} & 0.604{\scriptsize$\,\pm\,$0.051} & 0.572{\scriptsize$\,\pm\,$0.049} & 0.540{\scriptsize$\,\pm\,$0.012} & 0.004{\scriptsize$\,\pm\,$0.001} \\
  GNN + physics & \textbf{0.877}{\scriptsize$\,\pm\,$0.029} & 0.887{\scriptsize$\,\pm\,$0.023} & 0.725{\scriptsize$\,\pm\,$0.037} & 0.766{\scriptsize$\,\pm\,$0.036} & 0.581{\scriptsize$\,\pm\,$0.013} &
  0.008{\scriptsize$\,\pm\,$0.001} \\
  \rowcolor{gray!15}
  \textbf{FlowGMAE} & 0.863{\scriptsize$\,\pm\,$0.042} & \textbf{0.898}{\scriptsize$\,\pm\,$0.031} & \textbf{0.778}{\scriptsize$\,\pm\,$0.039} & \textbf{0.827}{\scriptsize$\,\pm\,$0.034} & \textbf{0.624}{\scriptsize$\,\pm\,$0.013} &
  \textbf{0.020}{\scriptsize$\,\pm\,$0.005} \\
\midrule
\end{tabular}}
\end{table}


\begin{figure}[t]
    \centering
    \includegraphics[width=\linewidth]{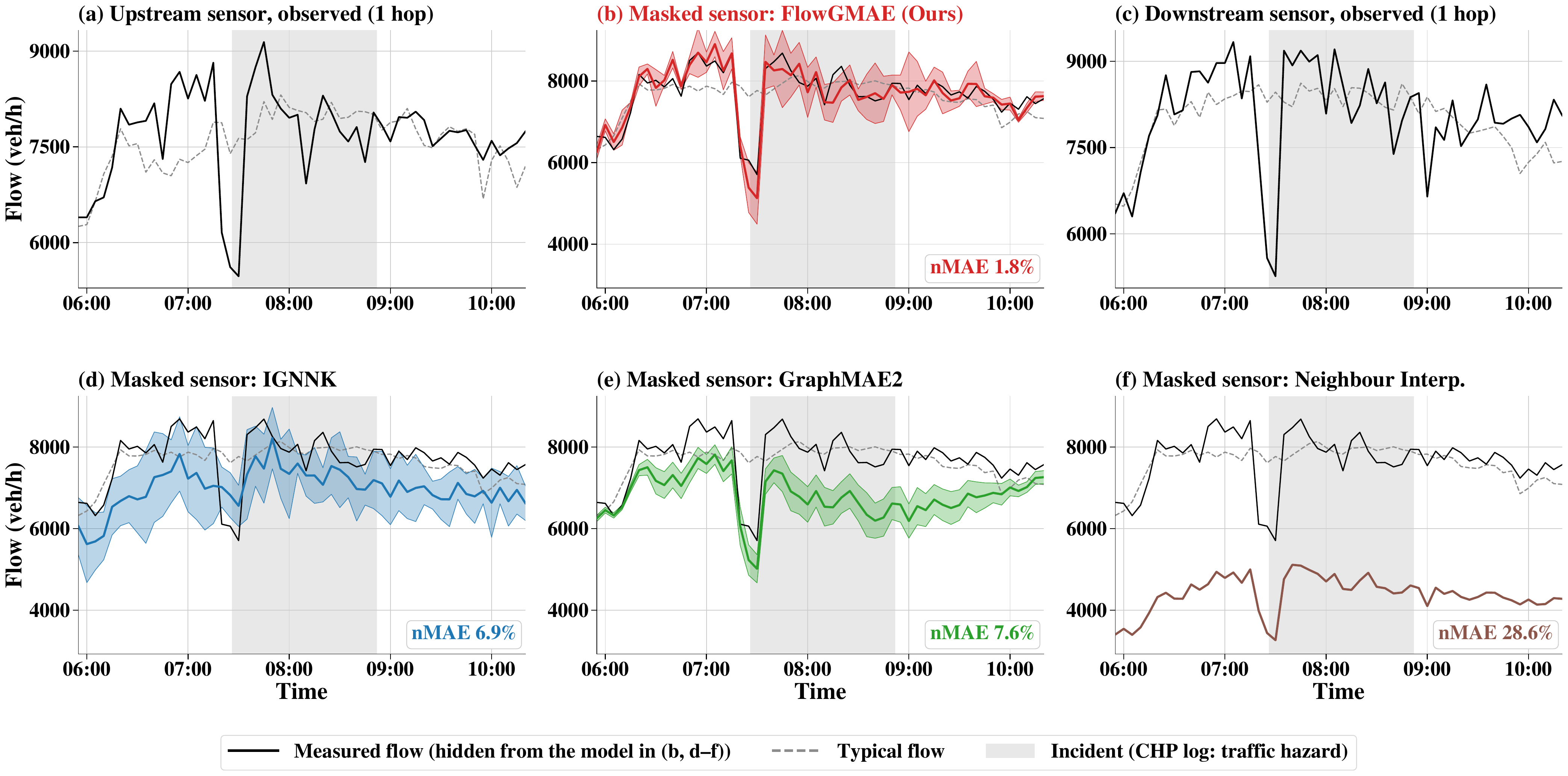}
    \caption{Real traffic incident at a masked detector (PeMS D4, CHP-reported traffic hazard,
  27 March 2017, 07:26; grey). (a, c) Observed upstream and downstream sensors show the flow
  drop. (b) The hidden detector: FlowGMAE recovers the drop more accurately compared to baselines.}

    \label{fig:incident}
\end{figure}

\subsection{Transfer learning}
\label{sec:exp_transfer}

We evaluate whether FlowGMAE can generalize to unseen road networks without retraining on target. As shown in Table~\ref{tab:transfer}, zero-shot FlowGMAE achieves an nMAE of 4.47\% on D4 and 6.38\% on D7, close to the target-trained results of 4.33\% and 6.06\%, respectively, while outperforming the baselines in both directions.

The ablations highlight the roles of pretrained time-series foundation models and physics in transfer. Replacing the frozen TSFM with an RNN increases the error, particularly on D7, while removing conservation increases the error on both datasets. These results suggest that the frozen TSFM provides transferable temporal features, while conservation offers complementary physical structure that can improve generalization across networks.

\begin{table}[t]
\centering\small
\caption{\textbf{Zero-shot transfer to unseen network.} All methods are trained on the source data (PeMSD7 $\rightarrow$ PeMSD4, PeMSD4 $\rightarrow$ PeMSD7) and applied without any training on the target data.}
\label{tab:transfer}
    \resizebox{0.82\linewidth}{!}{%
    \begin{tabular}{lrrrr}
    \toprule
    & \multicolumn{2}{c}{PeMSD7 $\rightarrow$ PeMSD4} & \multicolumn{2}{c}{PeMSD4 $\rightarrow$ PeMSD7} \\
    \cmidrule(lr){2-3}\cmidrule(lr){4-5}
    Method & nMAE (\%) & $R^2$ & nMAE (\%) & $R^2$ \\
    \midrule
    MLP & 10.87{\scriptsize$\,\pm\,$0.35} & 0.363{\scriptsize$\,\pm\,$0.005} & 9.80{\scriptsize$\,\pm\,$0.27} & 0.476{\scriptsize$\,\pm\,$0.017} \\
    GraphMAE2~\citep{hou2023graphmae2} & 8.94{\scriptsize$\,\pm\,$0.19} & 0.546{\scriptsize$\,\pm\,$0.016} & 8.37{\scriptsize$\,\pm\,$0.31} & 0.597{\scriptsize$\,\pm\,$0.026} \\
    IGNNK~\citep{wu2021inductive} & 7.81{\scriptsize$\,\pm\,$0.25} & 0.602{\scriptsize$\,\pm\,$0.057} & 7.19{\scriptsize$\,\pm\,$0.13} & \textbf{0.642}{\scriptsize$\,\pm\,$0.034} \\
    KITS~\citep{xu2025kits} & 7.81{\scriptsize$\,\pm\,$0.23} & 0.589{\scriptsize$\,\pm\,$0.043} & 7.26{\scriptsize$\,\pm\,$0.19} & 0.623{\scriptsize$\,\pm\,$0.018} \\
    GNN + physics & 
    7.60{\scriptsize$\,\pm\,$0.50} & 0.602{\scriptsize$\,\pm\,$0.045} & 9.58{\scriptsize$\,\pm\,$0.66} & 0.349{\scriptsize$\,\pm\,$0.123} \\
    \midrule
    FlowGMAE (w/ RNN) & 
    5.01{\scriptsize$\,\pm\,$0.45} & 0.816{\scriptsize$\,\pm\,$0.050} & 7.54{\scriptsize$\,\pm\,$1.33} & 0.416{\scriptsize$\,\pm\,$0.267} \\
    FlowGMAE (w/o conservation) & 
    5.49{\scriptsize$\,\pm\,$0.20} & 0.793{\scriptsize$\,\pm\,$0.022} & 6.81{\scriptsize$\,\pm\,$0.40} & 0.603{\scriptsize$\,\pm\,$0.040} \\
    \rowcolor{gray!15}
    \textbf{FlowGMAE} & \textbf{4.47}{\scriptsize$\,\pm\,$0.42} & \textbf{0.852}{\scriptsize$\,\pm\,$0.035} & \textbf{6.38}{\scriptsize$\,\pm\,$0.66} & 0.629{\scriptsize$\,\pm\,$0.091} \\
    \midrule
    \emph{FlowGMAE, trained on target} & 4.33{\scriptsize$\,\pm\,$0.34} & 0.839{\scriptsize$\,\pm\,$0.053} & 6.06{\scriptsize$\,\pm\,$0.51} & 0.659{\scriptsize$\,\pm\,$0.066} \\
    \bottomrule
    \end{tabular}}
    \end{table}

\section{Related Work}

\paragraph{Graph-Based Imputation.}
Graph-based imputation exploits relational dependencies to recover missing observations. GRAPE~\citep{you2020handling} uses graph representation learning for missing-data imputation, while Feature Propagation\citep{rossi2022unreasonable} recovers missing nodes features through graph diffusion. For temporal data, BRITS~\citep{cao2018brits} and
SAITS~\citep{du2023saits} model temporal dependencies, while IGNNK~\citep{wu2021inductive} and GRIN~\citep{cini2021filling} incorporate graph
structure into spatiotemporal imputation. Masked graph autoencoders, such as GraphMAE2~\citep{hou2023graphmae2, hou2022graphmae}, further learn representations by reconstructing masked features. Unlike these approaches, FlowGMAE operates on full physical network and explicitly constrains edge-flow reconstruction through conservation.

\paragraph{Physics-Informed Learning for Flow Networks.}
Physics-informed learning incorporates governing equations through training losses~\citep{raissi2019physics,karniadakis2021physics,jagtap2020conservative} or architectural constraints~\citep{beucler2021enforcing}. Recent approaches embed physical structure into graph-based solvers~\citep{brandstetter2022message,sanchez2020learning,gao2022physics} and combine conservation with learned regularization~\citep{da2020combining,smith2022physics}. FlowSymm~\citep{demirci2026flowsymm} uses group action theory to develop graph attention for flow completion. FlowGMAE instead combines conservation-based null-space reconstruction with masked graph learning and pretrained temporal representations for transferable virtual sensing.

\paragraph{Time-Series Foundation Models.}
Pretrained time-series foundation models, including Chronos~\citep{ansari2024chronos}, TimesFM~\citep{das2023decoder}, Lag-Llama~\citep{rasul2023lag}, Moirai~\citep{woo2024unified}, have demonstrated the potential of large-scale temporal pretraining for forecasting and representation learning with zero-shot transferability. FlowGMAE combines frozen pretrained TSFM with topology-aware graph learning and conservation-based reconstruction to support zero-shot virtual sensing across different networks.

\section{Conclusion}

We introduced FlowGMAE, a framework for reconstructing flows and detecting anomalies beyond physical sensor coverage. By combining graph learning with flow conservation, FlowGMAE recovers missing flows across the full network while preserving physical consistency. Experiments on traffic and power networks show improved reconstruction, particularly when sensors are sparse, and demonstrate how these estimates can help detect anomalies on unmonitored edges.
We also show that FlowGMAE can transfer between networks without retraining. A frozen time-series foundation model provides transferable temporal features, while the graph encoder and conservation projection adapt to each network's structure. Together, these results represent a step forward toward general-purpose foundation models for virtual sensing across physical networks with different topologies.
\newpage
\subsection*{AI use statement}

In this work, we used generative AI tools for editing the manuscript.
We have not used generative AI tools for developing research ideas,
and the rest of the required disclosure tasks are not applicable to this work.
Additionally, we used generative AI tools to improve code efficiency. We have reviewed all AI-assisted work. AI-generated code was verified and tested for correctness by the authors. We take responsibility for the final content of this work,
including text, claims, or artifacts produced with the aid of generative AI.

\bibliography{iclr2027_conference}
\bibliographystyle{iclr2027_conference}

\appendix

\newpage


\section{Summary of Notation}
\label{app:notation}

Table~\ref{tab:notation} summarizes the main mathematical symbols used throughout the paper.

\begin{table}[h]
\centering
\caption{Summary of notation used in FlowGMAE.}
\label{tab:notation}
\footnotesize
\resizebox{\textwidth}{!}{%
\begin{tabular}{lll}
\toprule
\textbf{Symbol} & \textbf{Domain / Shape} & \textbf{Description} \\
\midrule
\multicolumn{3}{l}{\textit{Network Topology \& Observability}} \\
$\mathcal{G} = (\mathcal{V}, \mathcal{E})$ & $|\mathcal{V}|=N, |\mathcal{E}|=M$ & Full physical directed flow network \\
$\mathbf{B}, \mathbf{B}_{\mathrm{int}}$ & $\{-1,0,1\}^{N \times M}$ & Incidence matrix and its internal-node rows \\
$\mathcal{E}_{\mathrm{obs}}, \mathcal{E}_{\mathrm{mis}}$ & $\mathcal{E}_{\mathrm{obs}} \cup \mathcal{E}_{\mathrm{mis}} = \mathcal{E}$ & Monitored edges and $d = |\mathcal{E}_{\mathrm{mis}}|$ unmonitored edges \\
$\mathcal{E}_{\mathrm{input}}, \mathcal{E}_{\mathrm{sup}}, \mathcal{E}_{\mathrm{eval}}$ & $\subset \mathcal{E}_{\mathrm{obs}}$ & Disjoint input, supervision, and evaluation edge sets \\
$\mathbf{m}, \tilde{\mathbf{m}}$ & $\{0,1\}^M$ & Inference sensor mask and sampled training mask \\
\midrule
\multicolumn{3}{l}{\textit{Network Variables \& Measurements}} \\
$\mathbf{Q}, \mathbf{q}_t, q_{e,t}$ & $\mathbb{R}^{M \times T}, \mathbb{R}^M, \mathbb{R}$ & Ground-truth flow matrix, time-$t$ vector, and edge flow \\
$\mathbf{Q}^{\mathrm{obs}}, \mathbf{q}_t^{\mathrm{obs}}, q_{e,t}^{\mathrm{obs}}$ & $\mathbb{R}^{M \times T}, \mathbb{R}^M, \mathbb{R}$ & Zero-filled observed flows ($m_e = 1$) \\
$\mathcal{X}, \mathbf{X}_t^{\mathrm{obs}}, \mathbf{x}_{e,t}^{\mathrm{obs}}$ & $\mathbb{R}^{M \times T \times p_a}, \mathbb{R}^{M \times p_a}, \mathbb{R}^{p_a}$ & Auxiliary measurements and zero-filled time-$t$ slices \\
$\mathbf{F}, \mathbf{f}_e$ & $\mathbb{R}^{M \times p_f}, \mathbb{R}^{p_f}$ & Static edge feature matrix and edge-$e$ feature vector \\
$\hat{\mathbf{Q}}, \hat{\mathbf{q}}_t, \hat{q}_{e,t}$ & $\mathbb{R}^{M \times T}, \mathbb{R}^M, \mathbb{R}$ & Reconstructed (completed) network flows \\
\midrule
\multicolumn{3}{l}{\textit{Conservation-Constrained Flow Space}} \\
$\mathbf{H}$ & $\{0,1\}^{M \times d}$ & Insertion matrix mapping $\mathcal{E}_{\mathrm{mis}}$ to $\mathcal{E}$ \\
$\mathbf{x}_t, \widehat{\mathbf{x}}_t$ & $\mathbb{R}^d$ & True and reconstructed missing flows on $\mathcal{E}_{\mathrm{mis}}$ \\
$\mathbf{A}, \mathbf{c}_t$ & Matrix, $\mathbb{R}^{N_{\mathrm{int}}}$ & Reduced incidence $\mathbf{B}_{\mathrm{int}}\mathbf{H}$ and boundary $-\mathbf{B}_{\mathrm{int}}\mathbf{q}_t^{\mathrm{obs}}$ \\
$\mathbf{x}_t^p$ & $\mathbb{R}^d$ & Minimum-norm particular solution $\mathbf{A}^\dagger \mathbf{c}_t$ \\
$\mathbf{P}$ & $\mathbb{R}^{d \times d}$ & Orthogonal projector $\mathbf{I}_d - \mathbf{A}^\dagger \mathbf{A}$ onto $\operatorname{null}(\mathbf{A})$ \\
$\mathbf{r}_t, \widetilde{\mathbf{r}}_t$ & $\mathbb{R}^d$ & True null-space residual and predicted residual \\
\midrule
\multicolumn{3}{l}{\textit{Model Architecture, Training \& Anomaly Scoring}} \\
$K, \boldsymbol{\alpha}, p_{\boldsymbol{\alpha}, k}$ & $\mathbb{N}, \mathbb{R}^K, [0,1]$ & Masking groups, learnable logits, and group probabilities \\
$W, q_{e,\tau}^{\mathrm{proxy}}$ & $\mathbb{N}, \mathbb{R}$ & Causal history length and proxy flow at step $\tau$ \\
$f_{\mathrm{TSFM}}, \psi, \mathbf{z}_{e,t}^{\mathrm{temp}}$ & --- & Frozen TSFM, projection layer, and temporal embedding \\
$\mathcal{C}_t$ & Tuple & Conditioning state tuple for the graph encoder \\
$\mathbf{h}_{e,t}^{(\ell)}, \mathbf{n}_t^{(\ell)}, \mathbf{g}_{e,t}^{(\ell)}$ & --- & Edge state, node aggregation, and edge message at layer $\ell$ \\
$f_{\theta}, f_{\mathrm{enc}}, f_{\mathrm{dec}}$ & --- & Full imputation model, encoder, and residual decoder \\
$\Omega, \mathcal{L}_{\mathrm{rec}}$ & Set, $\mathbb{R}_{\ge 0}$ & Supervised $(e,t)$ pairs and MSE reconstruction loss \\
$b_t, \bar{q}_e(b), \sigma_e(b)$ & --- & Context bin at time $t$, and normal training mean/std \\
$\hat{s}_{e,t}, \epsilon$ & $\mathbb{R}_{\ge 0}, \mathbb{R}_{>0}$ & Edge-level anomaly score and stability constant \\
\bottomrule
\end{tabular}%
}
\end{table}

\section{Data}
\label{app:data}

\paragraph{Traffic.}
We use two freeway networks of the California Performance Measurement System
(PeMS): District~4 (San Francisco Bay Area) and District~7 (Los Angeles). The
road graph is the OpenStreetMap motorway
network, with one directed edge per carriageway segment between junctions. Detector stations are attached to
edges by location, restricted by type (mainline and HOV detectors to mainline
edges, on- and off-ramp detectors to ramps) and ranked by agreement between the
detector direction and the edge bearing. We use 5-minute PeMS records for
2017. Junctions with both incoming and outgoing
edges give the conservation constraints of Eq.~\ref{eq:conservation}.

\paragraph{Power.}
ACTIVSg2000 is a 2{,}000-bus transmission network on the footprint of
Texas~\citep{birchfield2017grid}, with hourly load and wind and solar time series
for 2016~\citep{li2021creation}. Edges are the $3{,}206$ lines and transformers and one injection edge
from a ground node to every bus with load or generation, carrying its net
injection, so that active power is conserved at every bus; the ground node is a
boundary node. Conventional generators are dispatched at a common fraction of
their capacity that balances load, and line flows follow from a DC power flow.
Flows are signed and measured with Gaussian noise of standard deviation
$1\%$ of the flow plus $0.5$\,MW, and a random $20\%$ of edges carry a meter,
matching the traffic coverage.

For all networks, time is split chronologically into training, validation and
test periods ($70/10/20\%$). Table~\ref{tab:data_stats} summarises the datasets.

\begin{table}[h]
\centering\small
\caption{Dataset statistics.}
\label{tab:data_stats}
\begin{tabular}{lllrrrr}
\toprule
Dataset & Domain & Area & \#Nodes & \#Edges & Frequency & Coverage \\
\midrule
PeMS D4 & Traffic & San Francisco Bay Area & 7{,}935 & 9{,}360 & 5 min & 19.9\% \\
PeMS D7 & Traffic & Los Angeles & 7{,}541 & 9{,}039 & 5 min & 20.3\% \\
ACTIVSg2000 & Power & Texas  & 2{,}001 & 4{,}731 & 1 h & 20.0\% \\
\bottomrule
\end{tabular}
\end{table}

\section{Implementation Details}
\label{app:implementation}

All models are implemented in PyTorch~2.5, trained for $3{,}000$ gradient steps on a single
  NVIDIA RTX A6000, and evaluated with five folds of the masked detectors: each fold serves once
  as $\mathcal{E}_{\mathrm{eval}}$ while the remaining four form $\mathcal{E}_{\mathrm{sup}}$.
  Flow scales and all other edge statistics use $\mathcal{E}_{\mathrm{input}}\cup
  \mathcal{E}_{\mathrm{sup}}$ only. Hyperparameters are selected on a validation subset of
  $\mathcal{E}_{\mathrm{sup}}$ (25\%, validation period), never on $\mathcal{E}_{\mathrm{eval}}$.
  
  \paragraph{FlowGMAE.}
  Edge inputs are mapped to width $96$ and passed through four incidence-aware layers; a two-layer
  MLP decodes the residual, which is projected as in Eq.~\ref{eq:flow_completion}. 
  The temporal
  embedding is computed every hour from the preceding $144$ steps by a frozen
  Chronos-Bolt-Tiny~\citep{ansari2024chronos} and linearly projected to $16$ features. 
  We use AdamW (learning rate $3\cdot10^{-4}$, weight decay $10^{-4}$, cosine
  schedule), batches of $32$ time steps and gradient clipping at $1$. 

  
  \paragraph{Transfer.}
  No method has edge-specific parameters. For zero-shot transfer, a model trained on the source
  district is applied to the target district without training; $\mathbf A$, $\mathbf P$ and
  $\mathbf x_t^p$ are recomputed on the target network.

  \textcolor{black}{\paragraph{Power Grid Outage Simulation.}
 For each line outage, we use Line Outage Distribution Factors (LODFs) to calculate how flows change across the grid. We exclude outages that disconnect the network and verify flow conservation. We only include outages that change at least one observed branch by 5\% or more of the tripped line's original flow. A median of 7 observed branches change by more than 1 MW. Each eligible line has six scheduled outages, with no overlap. We score each outage using the maximum anomaly score during the event and compare it against outage-free 4-hour windows.}

\section{Virtual Sensing Example}
\label{app:virtual_sensing}

\begin{figure}[h]
\centering
\includegraphics[width=0.9\linewidth]{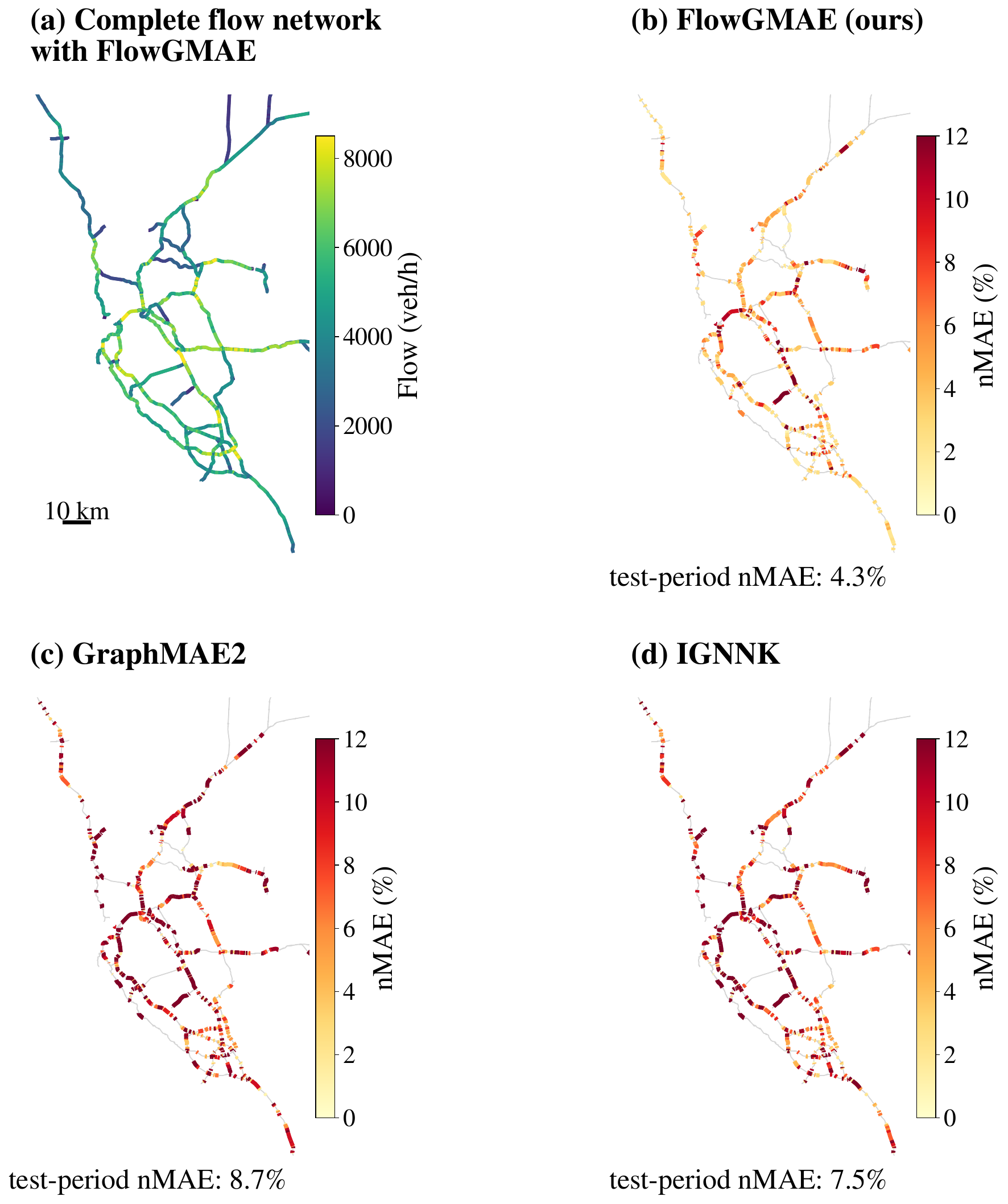}
\caption{Flow completion across PeMSD4 at one snapshot of the test period. \textbf{(a)} The
  completed flow network: measured flow where a working sensor reports, and
  FlowGMAE's reconstruction everywhere else, \textbf{including the segments that never carried a detector.}
  \textbf{(b--d)} Absolute error for FlowGMAE, GraphMAE2 and IGNNK at the held-out detectors, the only
  segments with ground truth, on a shared scale. Segments without a monitored sensor stay grey.}

\label{fig:virtual_sensing}
\end{figure}

Figure~\ref{fig:virtual_sensing} shows what virtual sensing produces across a whole network.
  Panel~(a) is the completed flow network: measured flow where a working sensor reports, and
  FlowGMAE's reconstruction everywhere else, including the segments that never carried a detector and
  for which no ground truth exists. The remaining panels show the error at the held-out detectors,
  the only segments where the reconstruction can be checked. FlowGMAE's errors stay low across the
  district, while GraphMAE2 and IGNNK degrade away from the instrumented corridors.

\section{Physics Ablation}
\label{sec:exp_ablation}

We conduct an ablation study to understand how each physics component contributes to FlowGMAE's reconstruction performance. Table~\ref{tab:physics_ablation} compares the full model with three variants, removing one or more components while keeping all other settings fixed.

\emph{No projection} retains the conservation-derived particular solution $\mathbf{x}_t^p$ as an input to the model but removes the null-space projection from the decoder. The predicted residual is added directly to $\mathbf{x}_t^p$, without restricting it to the conservation-consistent space. This variant tests whether explicitly constraining the learned residual improves reconstruction.

\emph{No conservation} removes both the particular solution $\mathbf{x}_t^p$ and the null-space projection. The decoder therefore predicts the flows on unknown edges directly, using only the learned representations from the graph encoder. This variant measures the contribution of conservation information to the reconstruction.

Finally, \emph{Physics only} uses the particular solution $\mathbf{x}_t^p$ without any learned correction. It reconstructs missing flows using only the observed measurements and the conservation equations. Since conservation alone may not uniquely determine all unknown flows, this variant helps assess how much additional information the learned residual provides.

Together, these variants separate the contributions of the conservation-derived solution, the null-space projection, and the learned residual. They allow us to examine whether physics alone is sufficient and whether combining conservation with graph learning improves flow reconstruction.

\begin{table}[h]
\centering\small
\caption{\textbf{Physics ablation on held-out detectors.} FlowGMAE is the model of Table~\ref{tab:imputation}.
Mean\,$\pm$\,standard deviation over the five folds; nMAE as in Table~\ref{tab:imputation}.}
\label{tab:physics_ablation}
\resizebox{\linewidth}{!}{%
\begin{tabular}{lrrrrrr}
\toprule
& \multicolumn{2}{c}{PeMS D4} & \multicolumn{2}{c}{PeMS D7} & \multicolumn{2}{c}{ACTIVSg2000} \\
\cmidrule(lr){2-3}\cmidrule(lr){4-5}\cmidrule(lr){6-7}
Variant & nMAE (\%) & $R^2$ & nMAE (\%) & $R^2$ & nMAE (\%) & $R^2$ \\
\midrule
\rowcolor{gray!15}
\textbf{FlowGMAE} (full) & \textbf{4.33}{\scriptsize$\,\pm\,$0.34} & \textbf{0.839}{\scriptsize$\,\pm\,$0.053} & \textbf{6.06}{\scriptsize$\,\pm\,$0.51} & \textbf{0.659}{\scriptsize$\,\pm\,$0.066} & \textbf{1.94}{\scriptsize$\,\pm\,$0.13} & \textbf{0.690}{\scriptsize$\,\pm\,$0.062} \\
No projection & 5.90{\scriptsize$\,\pm\,$2.93} & 0.786{\scriptsize$\,\pm\,$0.061} & 7.26{\scriptsize$\,\pm\,$0.15} & 0.576 {\scriptsize$\,\pm\,$0.013} & 3.02{\scriptsize$\,\pm\,$0.22} & 0.277{\scriptsize$\,\pm\,$0.163} \\
No conservation & 4.88{\scriptsize$\,\pm\,$0.22} & 0.837{\scriptsize$\,\pm\,$0.019} & 7.87{\scriptsize$\,\pm\,$0.30} & 0.629{\scriptsize$\,\pm\,$0.019} & 3.11{\scriptsize$\,\pm\,$0.33} & 0.224{\scriptsize$\,\pm\,$0.271} \\
\midrule
Conservation solve $\mathbf x^p$ only & 4.78{\scriptsize$\,\pm\,$0.36} & 0.835{\scriptsize$\,\pm\,$0.038} & 7.55{\scriptsize$\,\pm\,$0.71} & 0.523{\scriptsize$\,\pm\,$0.065} & 3.93{\scriptsize$\,\pm\,$0.24} & 0.084{\scriptsize$\,\pm\,$0.105} \\
\bottomrule
\end{tabular}}
\end{table}
\begingroup
\color{black}
\section{Ablation on Temporal encoder.}
Table~\ref{tab:temporal_ablation} replaces the frozen forecaster with learnable recurrent encoders and with other
pretrained forecasters (TSFM). Every encoder improves on using no history, by $0.3$ points of nMAE in D7. Chronos-bolt-tiny was the best performer we chose for final model.

\begin{table}[t]
\centering\small
\color{black}
\captionsetup{
    labelfont={color=black},
    textfont={color=black}
}
\caption{Performance with different temporal encoders.}
\label{tab:temporal_ablation}
\begin{tabular}{lrrrr}
\toprule
& \multicolumn{2}{c}{PeMS D4}
& \multicolumn{2}{c}{PeMS D7} \\
\cmidrule(lr){2-3}\cmidrule(lr){4-5}
Temporal encoder & nMAE (\%) & $R^2$
& nMAE (\%) & $R^2$ \\
\midrule
\quad RNN
& 4.51{\scriptsize$\,\pm\,$0.39}
& 0.820{\scriptsize$\,\pm\,$0.057}
& 6.48{\scriptsize$\,\pm\,$0.62}
& 0.631{\scriptsize$\,\pm\,$0.072} \\

\quad GRU
& 4.46{\scriptsize$\,\pm\,$0.36}
& 0.825{\scriptsize$\,\pm\,$0.055}
& 6.41{\scriptsize$\,\pm\,$0.59}
& 0.637{\scriptsize$\,\pm\,$0.069} \\

\quad LSTM
& 4.49{\scriptsize$\,\pm\,$0.38}
& 0.822{\scriptsize$\,\pm\,$0.056}
& 6.44{\scriptsize$\,\pm\,$0.60}
& 0.634{\scriptsize$\,\pm\,$0.070} \\

\quad Chronos-Bolt-Tiny (frozen)
& \textbf{4.33}{\scriptsize$\,\pm\,$0.34}
& \textbf{0.839}{\scriptsize$\,\pm\,$0.053}
& \textbf{6.06}{\scriptsize$\,\pm\,$0.51}
& \textbf{0.659}{\scriptsize$\,\pm\,$0.066} \\

\quad Chronos-Bolt-Small (frozen)
& 4.36{\scriptsize$\,\pm\,$0.35}
& 0.835{\scriptsize$\,\pm\,$0.054}
& 6.11{\scriptsize$\,\pm\,$0.53}
& 0.655{\scriptsize$\,\pm\,$0.067} \\

\quad Chronos-T5-Small (frozen)
& 4.40{\scriptsize$\,\pm\,$0.37}
& 0.831{\scriptsize$\,\pm\,$0.055}
& 6.18{\scriptsize$\,\pm\,$0.55}
& 0.649{\scriptsize$\,\pm\,$0.068} \\

\quad Chronos-2 (frozen)
& 4.38{\scriptsize$\,\pm\,$0.36}
& 0.833{\scriptsize$\,\pm\,$0.054}
& 6.14{\scriptsize$\,\pm\,$0.54}
& 0.653{\scriptsize$\,\pm\,$0.067} \\

\bottomrule
\end{tabular}
\end{table}

\endgroup
\color{black}
\section{Computational complexity} 

The conservation structure is computed once per network and observation mask. Given $\mathbf{A}\in\mathbb{R}^{n\times d}$, computing its SVD costs $O(nd\min(n,d))$ and provides the pseudoinverse $\mathbf{A}^{\dagger}$ and an orthonormal null-space basis $\mathbf{Z}\in\mathbb{R}^{d\times d_{\mathrm{free}}}$. Explicitly storing these matrices requires $O(nd+d\,d_{\mathrm{free}})$ memory. For a fixed topology and observation mask, these matrices are reused across all time steps. Each forward pass requires $O(L(\mathrm{nnz}(\tilde{\mathbf{A}})h+Mh^2))$ for the graph encoder and $O(d\,d_{\mathrm{free}})$ for the projection, implemented as $\mathbf{P}\mathbf{v}=\mathbf{Z}(\mathbf{Z}^{\top}\mathbf{v})$, without constructing the dense $d\times d$ projection matrix. FlowGMAE has 166K trainable parameters, and reconstructing the complete network at a given time step requires a single forward pass. Temporal embeddings from the frozen time-series foundation model can be precomputed and reused.

\textcolor{black}{\section{Physics-guided masking.}\label{app: masking}
The total unresolved dimension is
$d-\operatorname{rank}(A)=\operatorname{tr}(P)$.
For each missing edge $e$, we quantify its individual freedom by
$\rho_e=P_{ee}$, and partition candidate edges into $K$ groups according
to $\rho_e$. The group-sampling logits are learned using a
Gumbel--Softmax relaxation of Eq.~\ref{eq:learnable_masking}, allowing
the masking policy to emphasize physically difficult reconstruction cases.}

\textcolor{black}{\paragraph{Masking protocol.}
Approximately 20\% of network edges are instrumented. Of these,
50\% are assigned to inputs ($\mathcal{E}_{\mathrm{input}}$),
40\% to supervision ($\mathcal{E}_{\mathrm{sup}}$), and
10\% to evaluation ($\mathcal{E}_{\mathrm{eval}}$).
These splits remain fixed across training.
During masked training steps, we additionally hide 50\% of input
sensors, leaving approximately 5\% of all network edges observed.
The conservation projector is computed for each mask and
reused when the same mask is selected.}
\textcolor{black}{\paragraph{Uniform masking ablation.}
We compare physics-guided learnable masking with uniform random
masking under identical data splits, masking ratios, and
training settings. Table~\ref{tab:mask_ablation} shows the performance of our masking policy against uniform random masking. Our method has an advantage across all settings.
\begin{table}[t]
\centering
\color{black}
\captionsetup{
    labelfont={color=black},
    textfont={color=black}
}
\small
\caption{Uniform versus learnable masking on held-out edges.}
\label{tab:mask_ablation}
\begin{tabular}{lcccccc}
\toprule
& \multicolumn{2}{c}{PeMS D4}
& \multicolumn{2}{c}{PeMS D7}
& \multicolumn{2}{c}{ACTIVSg2000} \\
\cmidrule(lr){2-3}
\cmidrule(lr){4-5}
\cmidrule(lr){6-7}
Masking
& nMAE$\downarrow$ & $R^2\uparrow$
& nMAE$\downarrow$ & $R^2\uparrow$
& nMAE$\downarrow$ & $R^2\uparrow$ \\
\midrule
Uniform
& 4.61 & 0.91
& 6.39 & 0.87
& 3.82 & 0.94 \\
Learnable (ours)
& \textbf{4.33} & \textbf{0.93}
& \textbf{6.06} & \textbf{0.89}
& \textbf{3.57} & \textbf{0.96} \\
\bottomrule
\end{tabular}
\end{table}
}

\end{document}